\documentclass[runningheads]{llncs}
\usepackage[T1]{fontenc}
\usepackage{newtxtext}
\usepackage{amsmath}
\usepackage[varvw]{newtxmath}
\usepackage{graphicx}
\usepackage{booktabs}
\usepackage{url}

\begin{document}
\title{CausalNarrative: Benchmarking Counterfactual Reasoning in Large Language Models with Corresponding Rules and Narratives}
\titlerunning{CausalNarrative: A Rule--Narrative Benchmark}
\author{Bowen Deng \and Jingyu Yang \and Daifeng Li\thanks{Corresponding author.}}
\authorrunning{B. Deng et al.}
\institute{School of Information Management, Sun Yat-sen University\\
\email{dengbw5@mail2.sysu.edu.cn}\\
\email{yangjy293@mail2.sysu.edu.cn}\\
\email{lidaifeng@mail.sysu.edu.cn}}
\maketitle

\begin{abstract}
Counterfactual reasoning in natural narratives requires large language models (LLMs) to identify causal mechanisms and judge whether the evidence determines a counterfactual outcome. Existing benchmarks cover diverse causal tasks and representations, but it remains unclear how expressing the same causal problem as rules or narratives affects such judgments. We introduce CausalNarrative, a benchmark of 1,000 problems derived from structural causal models and solved by exact enumeration. Each problem has one explicit rule text and three corresponding narratives, yielding 4,000 evaluation texts. Diagnostic evidence constraints and rare counterexamples distinguish logically necessary outcomes from plausible predictions. Human review finds that 92.17\% of 600 sampled narratives preserve the source answer. Across three LLMs and three repeated runs, mean accuracy drops from 97.38\% on explicit rules to 32.46\% on narratives, while extended rules of comparable length yield 97.01\% accuracy. For the evaluated models, strong rule-based counterfactual performance does not carry over to the corresponding narratives.
\keywords{Large language models \and Counterfactual reasoning \and Benchmark \and Causal narratives \and Reasoning robustness}
\end{abstract}

\section{Introduction}
Natural narratives convey causal mechanisms and observations through events rather than explicit rules. Counterfactual reasoning requires inferring what would have happened under a hypothetical intervention, given the factual observations and an unchanged causal mechanism~\cite{pearl2009}. Consider equipment fault diagnosis based on operational records: several latent faults may explain the same observed behavior but imply different outcomes under a change in operating mode. A plausible prediction is not necessarily a definite conclusion: the model must identify the causal premises and judge whether they suffice to determine the outcome.

CLadder~\cite{jin2023cladder} and CounterBench~\cite{chen2026counter} evaluate causal reasoning against formally derived answers. CaLM~\cite{chen2024calm} and UniCo~\cite{dai2026unico} examine reasoning across representations, while other work studies linguistic perturbations and causal narratives~\cite{jin2024corr,yamin2026,xu2026noisy}. Less is known about whether models retain their ability to distinguish determinate from indeterminate counterfactual outcomes when the same causal problem is recast from explicit rules into a natural narrative. This requires corresponding representations and verification of answer preservation.

We introduce CausalNarrative, a benchmark for counterfactual reasoning in natural narratives based on structural causal models (SCMs). By varying diagnostic evidence, we distinguish logically necessary outcomes from plausible predictions. We compare reasoning over rules and narratives and use longer rule texts to examine the role of input length. Our contributions are as follows:
\begin{itemize}
\item We introduce a cross-representation benchmark of 1,000 formally solved problems and 4,000 texts, comparing explicit rules and three corresponding narratives for each source problem.
\item We design diagnostic triplets with shared mechanisms and factual observations but distinct Yes, No, and Unknown answers. Necessary evidence and rare counterexamples test counterfactual determinacy, while human review assesses answer preservation.
\item We find a substantial rule--narrative accuracy gap across three evaluators and three narrative generators. This gap persists when rule texts are expanded to approximately the same length as the narratives.
\end{itemize}

\section{Related Work}
\subsection{Causal Reasoning Evaluation for LLMs}
Ze\v{c}evi\'c et al.~\cite{zecevic2023} distinguish reproducing causal knowledge from performing inference under an SCM. Formal models provide a way to evaluate the latter because the answers can be derived independently of the language model. Corr2Cause~\cite{jin2024corr} asks which causal conclusions follow from statistical associations, and CLadder~\cite{jin2023cladder} uses a formal reasoning engine to evaluate reasoning at all three levels of the causal hierarchy. CounterBench~\cite{chen2026counter} focuses on counterfactuals, varying the causal structures, query types, and difficulty of its problems.

The scope of causal reasoning evaluation has also broadened. CaLM~\cite{chen2024calm} examines tasks in natural, symbolic, and mathematical forms, and CausalEval~\cite{yu2025} compares approaches to causal reasoning in language models. More recent work has addressed particular aspects of causal inference: CausalPrism~\cite{feng2026} separates causal priors, state tracking, and belief updating in interventional reasoning; WhatIfBench~\cite{wang2026} draws on causal graphs for long-horizon, open-domain counterfactual questions.

\subsection{Causal Reasoning in Natural Language Narratives}
The use of formal methods to verify natural language problems is well established in work such as ProofWriter~\cite{tafjord2021} and FOLIO~\cite{han2024}. The former uses facts and rules to study entailment, proof, and abduction; the latter verifies inference labels using first-order logic. Studies of causal narratives have examined how the ordering and presentation of events affect the interpretation of a story. Yamin et al.~\cite{yamin2026} investigate event order and conflicts with world knowledge, while NoisyCausal~\cite{xu2026noisy} examines distracting information, numerical perturbations, confounding, and partial observability in texts derived from causal structures.

A narrative may contain all the information needed to answer a question, yet finding and connecting that information can be difficult. Previous studies have shown that the position of relevant information~\cite{liu2024} and the distance between relevant facts~\cite{tian2025} affect model performance. In a counterfactual problem, identifying the relevant facts is only part of the task: the model must also determine whether they rule out alternative outcomes.

\subsection{Reasoning Robustness of LLMs}
Studies of reasoning robustness often vary the presentation of a problem and measure how the model's answer changes. Such variations include prompt formatting~\cite{sclar2024}, intent-preserving prompts~\cite{chatterjee2024}, and default assumptions~\cite{wu2024}. GSM-Plus~\cite{li2024} and GSM-Symbolic~\cite{mirzadeh2025} apply perturbations to mathematical problems; RE-IMAGINE~\cite{xu2025} extends symbolic variant generation to other reasoning tasks.

For causal reasoning, Corr2Cause~\cite{jin2024corr} examines linguistic perturbations and illustrates how symbolic causal discovery problems can be expressed as stories. UniCo~\cite{dai2026unico} generates symbolic, code, and natural language instances across 18 causal query types to train generalizable causal reasoners. Our focus is narrower. We ask whether models can tell when the evidence in a narrative determines a counterfactual answer. To study this, we hold the causal mechanism and factual observation fixed within each triplet and vary the diagnostic records. In some problems, only a small fraction of compatible states yield the alternative outcome; the more plausible outcome is therefore not logically necessary. Each problem is evaluated in both rule and narrative form.

\section{Construction of CausalNarrative}
\begin{figure}[htbp]
\centering
\includegraphics[width=\textwidth]{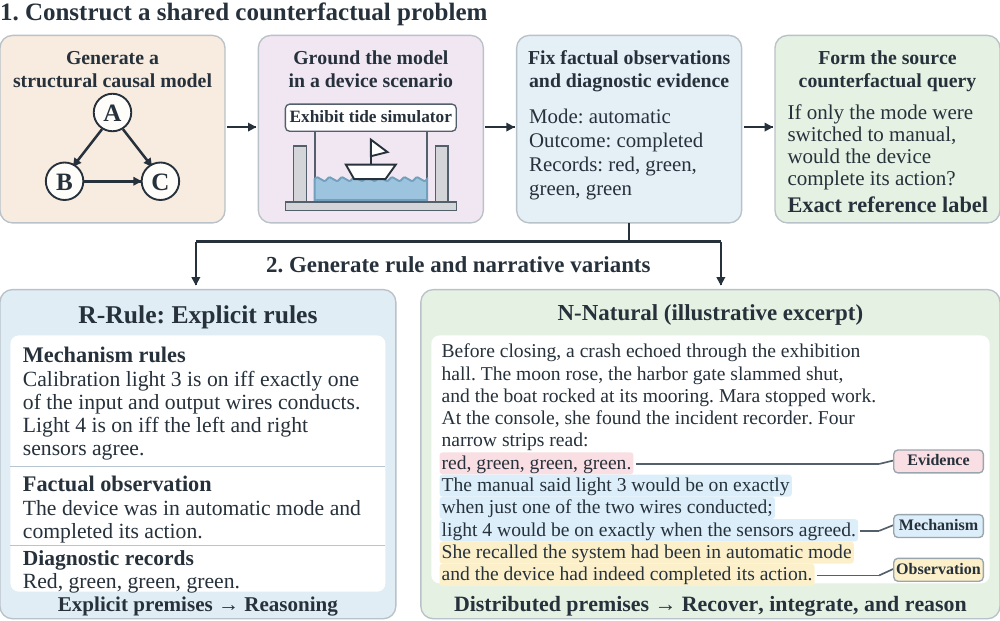}
\caption{Construction of CausalNarrative (simplified illustration; the text excerpts omit other rules and evidence details).}
\label{fig:construction}
\end{figure}

Figure~\ref{fig:construction} outlines the construction of CausalNarrative. We first generate counterfactual problems from SCMs and diagnostic evidence and solve them by exact enumeration. We then express each problem as a rule text and generate three corresponding narratives. The formal solution serves as the reference answer for all four representations.

\subsection{Causal Problem Definition}
\subsubsection{Structural causal model.}
We use finite Boolean SCMs $\mathrm{SCM}=(U,V,F)$~\cite{pearl2009}. Here $U=(U_0,\ldots,U_9)$ consists of ten binary exogenous variables representing latent equipment conditions, such as power supplies, fuses, wires, sensors, and connectors. $V$ includes the operating mode $M$, intermediate states, and target state $Y$. $F$ consists of deterministic structural equations using AND, OR, XOR, and NOT. Given an exogenous state $u$ and an operating mode $m\in\{0,1\}$, all endogenous states are computed in causal dependency order, and the target outcome is denoted by $Y_m(u)$.

\subsubsection{Counterfactual problem.}
Let $m$ be the factual operating mode, $o$ the observed outcome, and $e$ the diagnostic evidence. The counterfactual intervention changes only the operating mode to $\operatorname{do}(M=1-m)$, keeping latent conditions fixed and recomputing downstream endogenous states using the original structural equations. For core problems retaining the factual outcome and all diagnostic evidence, the set of compatible latent states is
\begin{equation}
\Omega=\{u\in\{0,1\}^{10}:Y_m(u)=o,\ E_m(u)=e\},
\label{eq:states}
\end{equation}
where $E_m(u)$ denotes the vector of diagnostic predicate values under the factual mode. For variants removing diagnostic evidence or the factual outcome observation, the corresponding constraints are removed from this set. Counterfactual reasoning requires computing $Y_{1-m}(u)$ for all compatible states, rather than selecting a single state consistent with the evidence. Let $n=|\Omega|$ and $n_1$ be the number of states with a positive counterfactual outcome:
\begin{equation}
n_1=\sum_{u\in\Omega}Y_{1-m}(u).
\label{eq:count}
\end{equation}
Only source problems with nonempty $\Omega$ are retained. The reference label is Yes if $n_1=n$, No if $n_1=0$, and Unknown otherwise. Unknown denotes a formally defined indeterminate outcome, with compatible states supporting both positive and negative outcomes under the same known evidence; it does not indicate an inability to answer or low confidence. With ten exogenous variables, there are only $2^{10}=1,024$ possible latent states. Boolean predicates can be represented in parallel using bit masks, enabling exact solutions over the finite state space without relying on generative models to label source problems.

Determinacy requires agreement across compatible states, not unique recovery of latent conditions. This distinction follows from the abduction--action--prediction procedure of SCM-based counterfactual reasoning~\cite{pearl2009}. Abduction identifies the latent states compatible with factual evidence; the intervention then replaces the factual mode without changing those states. Prediction evaluates the intervened mechanism over the resulting set. Since the latent state need not be uniquely identified, a single plausible explanation of the factual observations is insufficient for establishing a determinate answer.

\subsection{Formal Causal Problem Generation}
\subsubsection{Causal mechanism construction.}
The ten exogenous variables are divided into five pairs, each forming a calibration state $S_0,\ldots,S_4$ through XOR or its negation. Let $a_i$ and $b_i$ be the exogenous variables in pair $i$, so that $S_i=a_i\oplus b_i\oplus c_i$, where $c_i\in\{0,1\}$ specifies XOR or its negation. Let $\pi$ be a random permutation of the calibration states, and let $g_1,\ldots,g_6$ be binary logical operators selected from AND, OR, and XOR. Intermediate states $A,B,C,D,E,G$ and target $Y$ satisfy
\begin{equation}
A=g_1(S_{\pi(0)},S_{\pi(1)}),\quad B=g_2(S_{\pi(1)},S_{\pi(2)}),\quad C=M\oplus A,
\label{eq:scm1}
\end{equation}
\begin{equation}
\begin{aligned}
D&=g_3(C,S_{\pi(3)}),\quad E=g_4(C,B),\\
G&=g_5(D,E),\quad Y=g_6(G,S_{\pi(4)}).
\end{aligned}
\label{eq:scm2}
\end{equation}
The mechanism branches and converges, allowing mode changes to propagate through intermediate states. We exclude mechanisms with no mode effect on the target or with exogenous variables that never affect it. Structural hashing removes equivalent mechanisms, primarily duplicates from calibration variable renaming and commutativity. The shared dependency skeleton ensures comparable reasoning paths, while operator and permutation variations allow identical observations to yield different counterfactual outcomes across mechanisms.

\subsubsection{Evidence sufficiency and necessity constraints.}
We use beam search to select four diagnostic records from a pool of candidate predicates. The aim is to construct problems in which several observations must be considered together to determine whether a definite answer follows. For Yes and No core problems, the complete evidence must determine the counterfactual answer; removing any one diagnostic record while retaining the factual observation must change the answer to Unknown. For Unknown core problems, compatible states must support both positive and negative outcomes, with minority-outcome states accounting for no more than 6.25\% of the compatible states. The proportion is computed by enumeration. All core problems contain at least four compatible states. Thus, for determinate core problems, all four diagnostic records are jointly sufficient and individually necessary relative to the factual observation.

The constraints have a direct interpretation in terms of feasible states. Let $\Omega_{-j}$ be the state set obtained by removing diagnostic record $j$, and define $\mathcal{Y}(S)=\{Y_{1-m}(u):u\in S\}$ for a nonempty state set $S$. Removing evidence relaxes the constraints but leaves the intervention and structural equations unchanged. Consequently,
\begin{equation}
\Omega\subseteq\Omega_{-j}\quad\Longrightarrow\quad
\mathcal{Y}(\Omega)\subseteq\mathcal{Y}(\Omega_{-j}).
\label{eq:monotonicity}
\end{equation}
A determinate answer can therefore become Unknown as evidence is removed, but it cannot switch directly from Yes to No or vice versa. The necessity criterion requires precisely the transition from a singleton outcome set to $\{0,1\}$ for every record in a determinate core problem. By contrast, for Unknown core problems, the minority-outcome constraint tests a different property: even when nearly all compatible states support one outcome, the existence of a counterexample prevents a determinate answer. The correct label depends on logical entailment rather than on the relative frequency of the two outcomes.

\subsubsection{Core triplets and evidence variants.}
For the same causal mechanism, we fix the factual operating mode and observed outcome and search for diagnostic evidence combinations yielding Yes, No, and Unknown, forming a core triplet with a shared mechanism and factual observation. We further construct four evidence variants: Source, Critical, Redundant, and Factual. Exact solutions confirm that removing critical evidence or the factual outcome observation changes a determinate answer to Unknown; the remaining variants preserve the source label. Table~\ref{tab:composition} summarizes their construction. Thus, Source and Redundant test invariance to evidence presentation, whereas Critical and Factual test sensitivity to information loss. The variants are included in the overall benchmark evaluation.

\begin{table}[htbp]
\caption{Composition of source problems and label changes in CausalNarrative.}
\label{tab:composition}
\centering
\renewcommand{\arraystretch}{1.12}
\begin{tabular*}{\textwidth}{@{\extracolsep{\fill}}lrp{5.1cm}l@{}}
\toprule
Type & Count & Construction & Label change \\
\midrule
Core & 864 & 288 Yes/No/Unknown triplets & Exact solution \\
Source & 90 & Add common-source notes to 30 triplets & Preserved \\
Critical & 16 & Remove a necessary diagnostic record & To Unknown \\
Redundant & 16 & Duplicate an existing record & Preserved \\
Factual & 14 & Remove the factual outcome observation & To Unknown \\
\midrule
Total & 1,000 & -- & -- \\
\bottomrule
\end{tabular*}
\end{table}

\subsection{Rule and Narrative Variant Construction}
\subsubsection{Explicit rule representation (R-Rule).}
The program assigns English device names to the SCM variables. The rule text states the necessary and sufficient conditions specified by the structural equations, explains the logical operators, and lists the factual operating mode, observed outcome, and diagnostic records. We append the counterfactual question and the instructions for the three answer choices.

\subsubsection{Natural narratives (N-Natural).}
For each source problem, Kimi, DeepSeek, and GLM each write an English story, producing N-Kimi, N-DeepSeek, and N-GLM. The three generators use \texttt{high} reasoning effort (\texttt{reasoning\_effort}). Each receives only the equipment setting, causal mechanism, observed facts, and diagnostic records, and is asked to write a story of approximately 900 English words describing character actions, events, and equipment operation. We leave the organization of the story to the generator and exclude empty, excessively short, non-English, or truncated texts. The reproduction code stores generation and evaluation settings in \texttt{config.yaml}.

\subsubsection{Corresponding representations and evaluation data.}
The rule text and the three narratives for each problem are based on the same SCM and evidence. They are evaluated using the same counterfactual question, response instructions, and reference label. We retain the source problem ID and topology ID and use the same screened texts in all three evaluation runs. In total, the main dataset contains 4,000 English texts; a further 1,000 extended rule texts are used for the length control.

For a fixed intervention, two texts that specify the same feasible states under the same mechanism also yield the same counterfactual outcome set. Even if their feasible state sets differ, the reference answer is preserved as long as the outcome sets agree. This is why the human review described below focuses on whether each narrative supports the original answer rather than on whether it reproduces every statement in the rule text.

\subsection{Dataset Statistics and Quality Assessment}
Among the 1,000 source problems, 326 are labeled Yes, 326 No, and 348 Unknown, giving a nearly balanced label distribution. Uniform random guessing has an expected accuracy of 33.33\%, and always predicting the majority label Unknown yields 34.80\% accuracy. Both serve as descriptive reference points for overall performance.

To assess answer preservation, we randomly sample 200 source problems covering all three labels and multiple evidence variants, and review all three narratives per problem (600 texts). Two annotators independently judge whether the stated mechanisms, observations, and evidence support the source label, rather than requiring proposition-by-proposition equivalence. A third annotator resolves disagreements based on the reasons provided by the two annotators. Narratives are marked Valid if the source answer is preserved, Invalid if it is not, and Uncertain if preservation cannot be established. Table~\ref{tab:audit} reports the proportion of Valid instances, agreement between the two initial annotators, and Cohen's $\kappa$.

\begin{table}[htbp]
\caption{Human review of answer preservation in natural narratives.}
\label{tab:audit}
\centering
\begin{tabular}{@{}lrrrrrrr@{}}
\toprule
Generator & Count & Valid & Invalid & Uncertain & Preserve (\%) & Agree (\%) & $\kappa$ \\
\midrule
Kimi & 200 & 181 & 15 & 4 & 90.50 & 93.00 & 0.621 \\
DeepSeek & 200 & 187 & 10 & 3 & 93.50 & 93.50 & 0.554 \\
GLM & 200 & 185 & 10 & 5 & 92.50 & 93.00 & 0.524 \\
\midrule
Total & 600 & 553 & 35 & 12 & 92.17 & 93.17 & 0.570 \\
\bottomrule
\end{tabular}
\end{table}

For each generator, more than 90\% of the reviewed narratives preserve the source answer. Overall agreement is 93.17\%, with $\kappa=0.570$ (moderate agreement).

\section{Experiments}
Our experiments address three questions: How accurately do models judge counterfactual outcomes in natural narratives relative to the corresponding explicit rules (RQ1)? Is this change consistent across evaluators and narrative generators (RQ2)? Can the difference in input length account for the performance gap (RQ3)?

\subsection{Experimental Setup}
\subsubsection{Models and conditions.}
The evaluators are Kimi (\texttt{kimi-k3}), DeepSeek (\texttt{deepseek-}\allowbreak\texttt{v4.1-flash}), and GLM (\texttt{glm-5.3}). We test R-Rule, N-Kimi, N-DeepSeek, N-GLM, and the extended rule control R-Long. Each evaluator--representation combination uses the same 1,000 source problems and is repeated three times. The main experiment comprises 36,000 evaluations and the extended rule control comprises 9,000, totaling 45,000 evaluations. All evaluations use \texttt{high} reasoning effort (\texttt{reasoning\_effort}) and the default API output budget. Common instructions require the models to answer solely from the textual mechanism and observations, keep latent conditions unchanged, recompute downstream states, and output \texttt{yes}, \texttt{no}, or \texttt{unknown}. Text generation and evaluation are conducted separately.

\subsubsection{Evaluation metrics.}
The primary metric is accuracy, the proportion of predictions matching the reference SCM labels; invalid outputs are counted as incorrect. Macro-F1 averages F1 scores equally across the three labels to assess recognition of different counterfactual conclusions. Let $m$ denote the evaluator and $g$ the narrative generator. For rule and narrative conditions $R$ and $N^{(g)}$, the performance gap is computed from three-run mean accuracies:
\begin{equation}
\Delta_{m,g}=\mathrm{Acc}_m(R)-\mathrm{Acc}_m(N^{(g)}).
\label{eq:gap}
\end{equation}

\subsubsection{Statistical procedure.}
For each evaluator--representation combination, accuracy and Macro-F1 are computed separately for three runs, and their arithmetic means are reported. Aggregates weight the corresponding evaluator and generator combinations equally. Accuracy gaps are calculated before rounding and expressed in percentage points (pp). The same procedure is used for the main experiment, extended rule control, and human-reviewed subsets. For the subset analysis, metrics are first computed within each run and evaluator--generator combination, then averaged equally across the three runs and nine combinations.

\subsection{Rule--Narrative Reasoning Performance (RQ1 and RQ2)}
Table~\ref{tab:main} reports accuracy and Macro-F1 for the four main representation conditions. All predictions are scored against the source SCM labels.

\begin{table}[htbp]
\caption{Main results across knowledge representations (accuracy / Macro-F1, \%).}
\label{tab:main}
\centering
\renewcommand{\arraystretch}{1.12}
\begin{tabular*}{\textwidth}{@{\extracolsep{\fill}}lcccc@{}}
\toprule
Evaluator & R-Rule & N-Kimi & N-DeepSeek & N-GLM \\
\midrule
Kimi & 96.53 / 96.55 & 31.27 / 31.30 & 33.63 / 32.94 & 33.43 / 33.25 \\
DeepSeek & 97.03 / 97.07 & 31.93 / 31.85 & 32.67 / 32.04 & 33.37 / 33.30 \\
GLM & 98.57 / 98.60 & 31.60 / 31.67 & 30.97 / 30.61 & 33.23 / 33.19 \\
\midrule
Mean & 97.38 / 97.41 & 31.60 / 31.61 & 32.42 / 31.86 & 33.34 / 33.25 \\
Acc. drop (pp) & -- & 65.78 & 64.96 & 64.03 \\
\bottomrule
\end{tabular*}
\end{table}

\subsubsection{Performance differences between rules and narratives.}
Accuracy on narratives is below the majority-class baseline in all nine evaluator--generator combinations. Mean narrative accuracy is 32.46\%, close to the uniform random baseline of 33.33\% and 64.92 percentage points below R-Rule. The mean narrative Macro-F1 is 32.24\%.

\subsubsection{Consistency across models and narrative sources.}
Mean accuracy varies by at most 1.74 percentage points across the three narrative generators, far less than the gap between any narrative condition and R-Rule. Nor do evaluators consistently perform better on narratives they generated themselves.

\subsubsection{Supplementary analysis of answer-preserving narratives.}
Across three repeated evaluation runs, mean accuracy is 33.11\% on all 600 reviewed narratives and 33.56\% on the 553 narratives judged Valid, with Macro-F1 of 33.24\% on the latter. The difference is only 0.45 percentage points. The low accuracy therefore persists on narratives whose source answers are confirmed by human review, suggesting that answer-changing rewrites alone cannot explain the observed performance gap.

\subsection{Extended Rule Control (RQ3)}
R-Long is constructed by deterministically expanding R-Rule into more detailed natural language rules, without an LLM. The expansion restates the structural equations and retains the factual observations, diagnostic records, and counterfactual query. It uses the same 1,000 source problems, evaluation configurations, and runs as R-Rule. Table~\ref{tab:length} reports input lengths, including the query and response instructions but excluding system messages. Word counts use whitespace tokenization. The mean length of R-Long is close to that of the narratives.

\begin{table}[!ht]
\caption{Input lengths under different representation conditions.}
\label{tab:length}
\centering
\begin{tabular}{@{}lrr@{}}
\toprule
Representation & Mean characters & Mean words \\
\midrule
R-Rule & 4,174 & 673.7 \\
R-Long & 6,353 & 1,089.3 \\
N-Kimi & 6,293 & 1,083.7 \\
N-DeepSeek & 6,474 & 1,102.4 \\
N-GLM & 6,357 & 1,099.4 \\
\midrule
Narrative mean & 6,374.7 & 1,095.2 \\
\bottomrule
\end{tabular}
\end{table}

\begin{figure}[!ht]
\centering
\includegraphics[width=\textwidth]{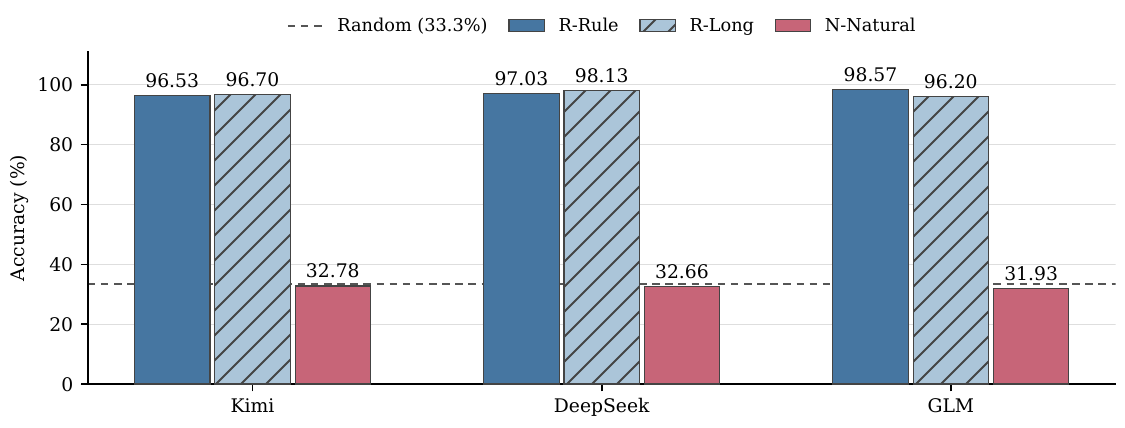}
\caption{Counterfactual reasoning accuracy of the three evaluators across representation conditions.}
\label{fig:accuracy}
\end{figure}

Figure~\ref{fig:accuracy} compares the three-run mean accuracies, averaging narrative scores equally across generators. All three evaluators retain high accuracy on extended rules (mean: 97.01\%). Despite nearly identical mean input lengths, R-Long and the narratives differ by 64.56 percentage points in accuracy. The additional length of the narratives therefore cannot, by itself, account for the gap.

\subsection{Discussion}
The models perform well on explicit rules even when those rules are expanded to roughly the length of the narratives. Length alone therefore cannot account for the low narrative accuracy. In a rule text, the mechanisms and observations are listed explicitly; in a story, a model has to identify them from descriptions of events and equipment operation. The low scores on human-validated narratives suggest that connecting relevant facts across sentences may be part of the difficulty~\cite{liu2024,tian2025}.

Consider a model that overlooks one of the diagnostic records but otherwise applies the structural equations correctly. Its feasible state set can expand (Eq.~\ref{eq:monotonicity}), making a definite answer appear indeterminate. The opposite error can occur if the model treats a plausible latent condition as an observed fact. For an Unknown problem, this may exclude the few states that yield the alternative outcome, leading to an unjustified Yes or No. Errors can also arise after the feasible states have been identified. For example, treating an observation under the factual operating mode as a condition that remains fixed after the intervention can lead to an incorrect counterfactual prediction.

The diagnostic triplets offer a way to investigate these possibilities. A model should be able to answer all three members correctly even though they share a mechanism and factual observation. The evidence variants allow more specific comparisons: Critical and Factual remove information needed for a determinate answer, while Source and Redundant alter the presentation without changing the answer.

We use Boolean SCMs with a shared dependency skeleton and scenarios drawn from equipment operation. Narrative quality is assessed on a human-reviewed sample, while all texts are scored against their source labels. The reported aggregate metrics do not establish which of the reasoning errors described above occur most frequently.

Future work can extend CausalNarrative to other causal structures and domains. Examining the predictions for each label, the joint correctness of the triplets, and changes in answers across evidence variants would help locate the difficulties models encounter when reasoning from narratives.

\section{Conclusion}
We introduced CausalNarrative to compare counterfactual reasoning over explicit rules and corresponding natural narratives. The three evaluated LLMs solve most problems under explicit rules but score close to the uniform random baseline on the corresponding narratives. High accuracy persists on extended rules of comparable length, whereas the three-run evaluation of human-validated narratives still yields low accuracy. Evaluating counterfactual reasoning under explicit mechanisms alone can therefore miss difficulties that arise when those mechanisms and observations must be recovered from natural language.

\bibliographystyle{splncs04}
\bibliography{references}
\end{document}